\documentclass{opt2026} 

\usepackage[utf8]{inputenc} 
\usepackage[T1]{fontenc}    
\usepackage{hyperref}       
\usepackage{url}            
\usepackage{booktabs}       
\usepackage{amsfonts}       
\usepackage{nicefrac}       
\usepackage{microtype}      
\usepackage{xcolor}         

\usepackage{graphicx}
\usepackage{subcaption}
\usepackage{enumitem}
\usepackage{caption}
\usepackage{stmaryrd}
\usepackage{csquotes}
\usepackage{lipsum}
\usepackage{multirow}
\usepackage{multicol}
\usepackage[dvipsnames]{xcolor}

\usepackage{amssymb}
\usepackage{mathtools}
\usepackage{tikz}
\usepackage{tikz-cd}
\usepackage{bm}
\usepackage{algorithm}
\usepackage{algorithmic}
\usepackage{xspace}
\usepackage{newfloat}
\usepackage{listings}
\usepackage{mathrsfs}
\usepackage{lineno}
\usepackage{lipsum}
\usepackage{dcolumn}
\usepackage{chngcntr}
\usepackage{centernot}
\usepackage{color}
\usepackage{subcaption}
\usepackage{listings}
\usepackage[capitalize,noabbrev]{cleveref}

\usepackage[most]{tcolorbox}
\tcbset{
  highlightbox/.style={
    colback=blue!5!white,
    colframe=blue!75!black,
    boxrule=0.8pt,
    arc=2mm,
    left=1mm,
    right=1mm,
    top=1mm,
    bottom=1mm,
    boxsep=2mm
  }
}

\newcommand{\packagename}{\texttt{TorchTangents}}
\newcommand{\jaxlib}{\texttt{neural-tangents}}

\title{TorchTangents: An Accessible Bridge for Architecture-Preconditioned Optimizers}

\optauthor{%
\Name{Joshua DeOliveira} \Email{jcdeoliveira@wpi.edu}\\
\Name{Elke Rundensteiner} \Email{rundenst@wpi.edu}\\
\addr Worcester Polytechnic Institute, Worcester, Massachusetts, USA}

\begin{document}

\maketitle

\begin{abstract}
Standard gradient descent operates natively in parameter space, remaining mathematically blind to a neural-network's particular architecture or to intra-layer parameter interactions. Recent optimization strategies, such as Muon, have demonstrated success by altering this dynamic and enforcing layer-wise spectral constraints to enable the early amplification of weak signals that would otherwise be dominated by batch noise. In this paper, we aim to go beyond Muon and further posit that explicit architecture-preconditioned optimization is an intriguing frontier for stabilizing wide minima. However, there exists currently a gap between how to extract meaningful architectural biases useful for preconditioning training. We propose NTK-related architectural properties could serve as a promising family of signals to utilize as a training preconditioner. To achieve this, we introduce TorchTangents, a PyTorch-native engine designed to bridge infinite-width neural tangent kernel theory with finite-width empirical optimization. The library introduces an API to dynamically convert standard network layers into their mathematically exact infinite-width kernels without requiring architectural rewrites, and in turn, serves as a new foundation upon which architecturally-preconditioned optimizers can be built from. We empirically demonstrate TorchTangents' parity within $0.01\%$ of the existing JAX-based neural-tangents NTK library, as well as superior performance in uncompiled execution. \packagename{} is available at: \url{https://github.com/deoliveirajoshua/torchtangents}
\end{abstract}


\section{Introduction}
\label{sec:introduction}
\textbf{Background.} Standard deep learning optimization algorithms operate natively in parameter space, mapping loss gradients to contravariant updates via a flat Euclidean metric \cite{kingma2014adam}. Consequently, these methods remain mathematically blind to the inductive biases and functional topology that is governed by a network's architecture \cite{mansour2019deep, mukhoti2021deterministic, wang2023theoretical, bachmann2023scaling}. While recent strategies such as Muon \cite{jordan2024muon} enforce layer-wise spectral constraints to uniformly amplify weak signals, they treat the network as decoupled matrices, leaving models vulnerable to representational drift \cite{shen2025convergence} or worse: catastrophic overfitting. We posit that explicit architecture-preconditioned optimization should be further researched to stabilize wide minima. However, to successfully stabilize these minima in this way, the optimizer must structurally ingest the architectural mapping prior to training. Having optimizers fully capturing these priors remains a  fundamentally open problem, as there is limited work currently in having an explicit mathematical formalization of how a network's inductive bias affects training dynamics.

\textbf{NTKs for Finding Training Priors.} Neural Tangent Kernels (NTKs) are a signal formed by the dot product of two sample's gradients under the same neural network parameterization: $\Theta(x^{\prime}, x^{\prime\prime}; \theta) = \langle \nabla_{\theta}f(x^{\prime}; \theta), \nabla_{\theta}f(x^{\prime\prime}; \theta) \rangle$. In the infinite-width limit, where the number of neurons in hidden layers approach infinitely many, NTKs provide a mathematically rigorous framework for extracting architectural prior information \cite{bietti2019inductive, deoliveira2025surprising}. As hidden layers tend to infinity, training dynamics are governed by a deterministic covariance structure and have been a well-researched domain of deep learning \cite{jacot2018neural}. The NTK exactly captures the local tangent space of the architectural map, and presents a highly promising family of signals for optimization preconditioners \cite{deoliveira2026neural}. Moreover, there has been rigorous work to show that for any neural architecture, there exists a Neural Tangent Kernel \cite{yang2020tensor}, and the kernel is positive definite under the assumption of non-polynomial activation functions \cite{carvalho2025positivity}. Preliminary work has shown that parameter updates that are projected strictly onto this tangent space can exploit a network's internal symmetries, and gain greater  control over training dynamics \cite{deoliveira2026neural}.

\textbf{Problem.} Translating these continuous projections from the infinite-width NTK into applied software exposes a severe limitation in existing functional frameworks. The foundational NTK library, the JAX-based \texttt{neural-tangents} \cite{neuraltangents2020}, has been used prolifically to empirically study NTKs in their finite and infinite-width limits. However, relying on \texttt{neural-tangents} is no longer a trivial or viable foundation for the broader community due to two critical issues. Firstly, the deep learning community is overwhelmingly rooted in the PyTorch ecosystem \cite{alawi2025comparative}, and JAX-native models cannot easily interoperate with PyTorch-native workflows \cite{paszke2019pytorch}. Historically, researchers evaluating real-world, finite-width networks in PyTorch are forced to completely rewrite and duplicate their modeling architectures in JAX simply to extract the corresponding NTKs due to being in two distinct frameworks. This creates immense friction and structurally isolates deep learning theoreticians from the majority of the community working with cutting-edge empirical models \cite{liu2025muon, riabinin2025gluon}. Secondly, the original JAX \texttt{neural-tangents} codebase has been archived since May 2025, leaving researchers without an actively maintained software avenue for exploring kernel dynamics.

\textbf{Proposed Solution.} To resolve this fragmentation, we introduce TorchTangents, a PyTorch-native engine engineered to bridge infinite-width kernel theory with finite-width empirical optimization. Rather than serving merely as an analytical tool, TorchTangents deeply embeds the exact analytical kernel into PyTorch's autograd execution engine, empowering researchers to differentiate through the kernel with respect to the input space on-the-fly. Through a novel lifting API, \texttt{tt.convert.lift}, standard PyTorch modules are dynamically converted into mathematically equivalent infinite-width kernels without architectural rewrites. By establishing this dynamic computational foundation, TorchTangents serves as the interface upon which a new class of architecturally-preconditioned optimizers can be built.

In summary, our core contributions are as follows:
\begin{itemize}
    \item We introduce TorchTangents, a PyTorch-native framework to bridge infinite-width neural tangent kernel theory with finite-width empirical optimization to establish a new class of architecturally-preconditioned optimizers that can be built.

    \item We validate TorchTangents' parity with the JAX-based \jaxlib{} across 136 numerical tests, demonstrating agreement within a relative tolerance of $0.01$\%.

\end{itemize}

\section{Related Work}
\label{sec:related_work}
\textbf{Infinite-Width Limits and NTK Software.} The introduction of the Neural Tangent Kernel (NTK) provided a mathematically rigorous framework for analyzing the training dynamics of highly overparameterized neural networks \cite{jacot2018neural}. To make this continuous space accessible for applied research, \citet{neuraltangents2020} introduced \texttt{neural-tangents}, a foundational JAX-based library for extracting exact NNGP and NTK covariance matrices. While highly successful for empirical probing of training, inference, and Gram matrix construction, its isolation within the JAX ecosystem and subsequent archival have created significant friction for the broader, PyTorch-centric deep learning community.

\textbf{Spectral Preconditioning and Optimization.} Standard deep learning optimizers, such as standard SGD and Adam \cite{kingma2014adam}, operate natively in parameter space. Recent strategies, such as the Muon optimizer, attempt to stabilize optimization by applying Newton-Schulz iteration \cite{kovarik1970some} to weight gradients, bounding the maximum singular value uniformly across all layers \cite{jordan2024muon}. While this spectral whitening enables the early extraction of weak signals, it treats the network as decoupled matrices. Consequently, methods like Muon ignore structural architectural mappings, remaining vulnerable to representational drift and introducing instability near convergence. 


\textbf{Architecture-Aware Priors.} Classical methods such as \textsc{K-FAC}\cite{martens2015optimizing} incorporate architectural structure empirically by approximating per-layer Fisher curvature. In contrast, recent NTK work has shown empirically \cite{nguyen2021dataset, loo2022efficient, deoliveira2025surprising, seleznova2026gradpca} and theoretically \cite{seleznova2026long} that analytical Gram matrices constructed from an architecture's infinite-width NTK serve as closed-form proxies. Complementary work in geometric deep learning has further characterized internal architectural symmetries across finite-width networks \cite{bronstein2017geometric}, infinite-width limits \cite{deoliveira2026neural}, and infinite-width ensembles \cite{gerken2024emergent}.

\section{Parity of \packagename{} with \jaxlib{}}
\label{sec:parity}
\texttt{TorchTangents} strives for rigorous, near-identical mathematical parity with the original JAX-based \texttt{neural-tangents} software. The core primitives essential for constructing standardized and hierarchical architectures were re-implemented into PyTorch, utilizing design techniques from \citet{neuraltangents2020}. This includes extensive one-to-one porting covering linear transformations (\texttt{Linear}, \texttt{Conv}, \texttt{Conv2d}, \texttt{Conv3d}, \texttt{Self-Attention}), spatial tracking (\texttt{AvgPool}, \texttt{GlobalAvgPool}, \texttt{SumPool}, \texttt{GlobalSumPool}), and $19$ non-linear activation functions. For  architectural combinations that are not purely sequential such as skip connections or ResNet blocks, we further replicate the core functionality found in \jaxlib{}'   \texttt{Parallel}, \texttt{FanOut}, \texttt{FanInSum} into PyTorch's \texttt{nn.Module} interface. 

In order to evaluate the functional parity of the well-known \jaxlib{}, we conduct a comprehensive empirical evaluation on a custom testbed of $136$ tests to measure their similarity of results. When treating all numerical results from \jaxlib as the gold standard, we confirm that \packagename{} is within a relative tolerance of no more than $\pm 0.01\%$ of the same numerical calculations found via \jaxlib.

\section{Performance Benchmarks and Example Workflow}
\label{sec:examples}
Below is an example how \packagename{} can integrate into existing PyTorch workflows:

\begin{tcolorbox}[highlightbox]
\textbf{Example of using the \packagename{} API.}
\vspace{-0.2cm}
\scriptsize
\begin{lstlisting}[
    language=Python,
    frame=tb,
    framesep=0.5mm,
    basicstyle=\ttfamily\scriptsize,
    keywordstyle=\color{blue},
    commentstyle=\color{gray},
    stringstyle=\color{teal},
    columns=fullflexible,
    showstringspaces=false,
    breaklines=true
]
import torch
import torch.nn as nn
import torchtangents as tt

x_1 = torch.randn(5, 10) #Batch of 5 samples
f = nn.Sequential(nn.Linear(10, 64), nn.ReLU(), nn.Linear(64, 5)) #Pure PyTorch NN.

model_kernel_fn = tt.convert.lift(f).inf_kernel #Converts f to a callable kernel func
batch_gram = model_kernel_fn(x_1) #Gram matrix of x_1 under f's infinite-width NTK
\end{lstlisting}
\end{tcolorbox}

We further evaluate the empirical runtime of PyTorch's \texttt{TorchTangents} against the reference JAX library \jaxlib{} for computing analytical infinite-width NTK Gram matrices $\Theta^{(L)}_{\infty}$ (Eq. \ref{eq:inf_NTK_eqs})\footnote{where $x, x' \in \mathbb{R}^{d_{\text{in}}},\; \phi \colon \mathbb{R} \to \mathbb{R} \text{ is the nonlinear activation function with derivative } \dot{\phi}$.} across three architectures. Specifically, we measure the time required to compute the exact infinite-width analytical NTK for: (i)~a 10-layer \texttt{ReLU} MLP (width $512$, $10$-class output) on inputs in $\mathbb{R}^{64}$ (batch size $128$); (ii)~a convolutional network (\texttt{CNN}) operating on $3$-channel $32\times 32$ images (batch size $4$), consisting of three \texttt{Conv2D}--\texttt{ReLU} blocks ($32, 64, 128$ channels, $3\times 3$ kernels), $2\times 2$ average pooling, and a $10$-class linear readout; and (iii)~a \texttt{WideResNet} ($k=1$, block size $1$) on $3$-channel $32\times 32$ images (batch size $4$), comprising an initial $16$-channel $3\times 3$ convolution, three residual groups ($16, 32, 64$ channels with stride-$(2,2)$ downsampling and projection shortcuts), $8\times 8$ average pooling, and a $10$-class linear readout. 

\begin{equation}\label{eq:inf_NTK_eqs}
\begin{aligned}
\Sigma^{(0)}_{\infty}(x, x') &= \Theta^{(0)}_{\infty}(x, x') = \frac{\sigma_w^2}{d_{\text{in}}} \langle x, x' \rangle + \sigma_b^2, \\
\Sigma^{(\ell+1)}_{\infty}(x, x') &= \sigma_w^2 \, \mathbb{E}_{(u, v) \sim \mathcal{N}\left(0,\, \Lambda^{(\ell)}_{\infty}(x, x')\right)}\!\big[\phi(u)\,\phi(v)\big] + \sigma_b^2, \\
\Theta^{(\ell+1)}_{\infty}(x, x') &= \Sigma^{(\ell+1)}_{\infty}(x, x') + \sigma_w^2 \, \mathbb{E}_{(u, v) \sim \mathcal{N}\left(0,\, \Lambda^{(\ell)}_{\infty}(x, x')\right)}\!\big[\dot{\phi}(u)\,\dot{\phi}(v)\big]\, \Theta^{(\ell)}_{\infty}(x, x'), \\
\Lambda^{(\ell)}_{\infty}(x, x') &= \begin{pmatrix} \Sigma^{(\ell)}_{\infty}(x, x) & \Sigma^{(\ell)}_{\infty}(x, x') \\ \Sigma^{(\ell)}_{\infty}(x', x) & \Sigma^{(\ell)}_{\infty}(x', x') \end{pmatrix}.
\end{aligned}
\end{equation}

\begin{table}[t!]
\centering
\scriptsize
\caption{Uncompiled runtime ($\text{mean}_{\pm \text{std}}$) for MLP, CNN, and ResNet architectures between \texttt{TorchTangents} (\texttt{tt}) and \texttt{neural-tangents} (\texttt{nt}) across FP16, FP32, and FP64.}
\label{tab:parity_eager}
\begin{tabular}{llcccccc}
\toprule
 &  & \multicolumn{2}{c}{\textbf{MLP ($\mu$s / NTK)}} & \multicolumn{2}{c}{\textbf{CNN (ms / NTK)}} & \multicolumn{2}{c}{\textbf{ResNet (ms / NTK)}} \\
\cmidrule(lr){3-4} \cmidrule(lr){5-6} \cmidrule(lr){7-8}
\textbf{Hardware} & \textbf{Prec.} & \texttt{tt} (ours) & \texttt{nt} (original) & \texttt{tt} (ours) & \texttt{nt} (original) & \texttt{tt} (ours) & \texttt{nt} (original) \\
\midrule\midrule
RTX 4090 & FP16 & $0.461_{\pm 0.080}$ & $7.023_{\pm 0.686}$ & $0.81_{\pm 0.05}$ & $4.50_{\pm 0.20}$ & $1.11_{\pm 0.08}$ & $17.33_{\pm 1.14}$ \\
         & FP32 & $0.634_{\pm 0.211}$ & $7.210_{\pm 0.729}$ & $1.27_{\pm 0.03}$ & $4.28_{\pm 0.15}$ & $1.70_{\pm 0.02}$ & $19.54_{\pm 1.55}$ \\
         & FP64 & $0.667_{\pm 0.216}$ & $7.283_{\pm 0.730}$ & $2.78_{\pm 0.11}$ & $4.24_{\pm 0.17}$ & $3.89_{\pm 0.09}$ & $19.13_{\pm 1.67}$ \\
\midrule
L40S & FP16 & $0.537_{\pm 0.008}$ & $9.616_{\pm 1.369}$ & $4.24_{\pm 0.01}$ & $4.89_{\pm 0.51}$ & $5.73_{\pm 0.76}$ & $25.37_{\pm 4.01}$ \\
     & FP32 & $0.546_{\pm 0.003}$ & $9.712_{\pm 1.510}$ & $4.24_{\pm 0.01}$ & $5.34_{\pm 0.98}$ & $5.52_{\pm 0.02}$ & $20.63_{\pm 3.23}$ \\
     & FP64 & $0.551_{\pm 0.006}$ & $9.716_{\pm 1.541}$ & $4.24_{\pm 0.01}$ & $5.25_{\pm 1.05}$ & $5.56_{\pm 0.07}$ & $24.18_{\pm 4.46}$ \\
\midrule
A100 & FP16 & $0.724_{\pm 0.008}$ & $10.300_{\pm 1.241}$ & $2.08_{\pm 0.02}$ & $5.38_{\pm 0.05}$ & $3.27_{\pm 0.79}$ & $28.26_{\pm 2.34}$ \\
     & FP32 & $0.741_{\pm 0.008}$ & $10.488_{\pm 1.465}$ & $2.08_{\pm 0.01}$ & $5.50_{\pm 0.06}$ & $3.20_{\pm 0.01}$ & $28.54_{\pm 2.67}$ \\
     & FP64 & $0.743_{\pm 0.011}$ & $10.436_{\pm 1.377}$ & $2.08_{\pm 0.01}$ & $5.48_{\pm 0.03}$ & $3.19_{\pm 0.02}$ & $28.51_{\pm 2.58}$ \\
\midrule
H100 & FP16 & $0.474_{\pm 0.016}$ & $7.923_{\pm 0.975}$ & $1.27_{\pm 0.02}$ & $3.99_{\pm 0.14}$ & $2.07_{\pm 0.63}$ & $21.59_{\pm 1.87}$ \\
     & FP32 & $0.478_{\pm 0.002}$ & $8.055_{\pm 1.076}$ & $1.28_{\pm 0.01}$ & $4.12_{\pm 0.62}$ & $2.03_{\pm 0.04}$ & $21.66_{\pm 1.85}$ \\
     & FP64 & $0.487_{\pm 0.040}$ & $8.058_{\pm 0.957}$ & $1.28_{\pm 0.01}$ & $4.12_{\pm 0.62}$ & $2.04_{\pm 0.05}$ & $21.48_{\pm 1.98}$ \\
\midrule
H200 & FP16 & $0.502_{\pm 0.017}$ & $8.222_{\pm 1.382}$ & $1.06_{\pm 0.02}$ & $4.13_{\pm 0.21}$ & $1.85_{\pm 0.60}$ & $22.88_{\pm 2.64}$ \\
     & FP32 & $0.509_{\pm 0.007}$ & $8.418_{\pm 1.449}$ & $1.07_{\pm 0.02}$ & $4.24_{\pm 0.77}$ & $1.80_{\pm 0.01}$ & $22.87_{\pm 2.85}$ \\
     & FP64 & $0.514_{\pm 0.003}$ & $8.362_{\pm 1.512}$ & $1.07_{\pm 0.03}$ & $4.30_{\pm 0.75}$ & $1.82_{\pm 0.09}$ & $22.45_{\pm 2.95}$ \\
\bottomrule
\end{tabular}
\end{table}

\begin{table}[h!]
\centering
\scriptsize
\caption{Compiled runtime ($\text{mean}_{\pm \text{std}}$) for MLP, CNN, and ResNet architectures between \texttt{TorchTangents} (tt) with \texttt{torch.compile} and \texttt{neural-tangents} (nt) with \texttt{jax.jit}.}
\label{tab:parity_compiled}
\begin{tabular}{llcccccc}
\toprule
 &  & \multicolumn{2}{c}{\textbf{MLP ($\mu$s / NTK)}} & \multicolumn{2}{c}{\textbf{CNN (ms / NTK)}} & \multicolumn{2}{c}{\textbf{ResNet (ms / NTK)}} \\
\cmidrule(lr){3-4} \cmidrule(lr){5-6} \cmidrule(lr){7-8}
\textbf{Hardware} & \textbf{Prec.} & \texttt{tt} (ours) & \texttt{nt} (original) & \texttt{tt} (ours) & \texttt{nt} (original) & \texttt{tt} (ours) & \texttt{nt} (original) \\
\midrule\midrule
RTX 4090 & FP16 & $0.155_{\pm 0.025}$ & $0.008_{\pm 0.003}$ & $0.29_{\pm 0.03}$ & $0.31_{\pm 0.03}$ & $0.46_{\pm 0.05}$ & $0.77_{\pm 0.05}$ \\
         & FP32 & $0.140_{\pm 0.029}$ & $0.013_{\pm 0.003}$ & $0.51_{\pm 0.03}$ & $0.49_{\pm 0.07}$ & $0.80_{\pm 0.03}$ & $0.81_{\pm 0.20}$ \\
         & FP64 & $0.164_{\pm 0.034}$ & $0.081_{\pm 0.015}$ & $1.55_{\pm 0.04}$ & $0.90_{\pm 0.01}$ & $1.95_{\pm 0.02}$ & $1.28_{\pm 0.13}$ \\
\midrule
L40S & FP16 & $0.518_{\pm 0.019}$ & $0.004_{\pm 0.000}$ & $1.52_{\pm 0.00}$ & $0.28_{\pm 0.00}$ & $2.52_{\pm 0.02}$ & $0.41_{\pm 0.00}$ \\
     & FP32 & $0.545_{\pm 0.007}$ & $0.004_{\pm 0.000}$ & $1.52_{\pm 0.00}$ & $0.28_{\pm 0.00}$ & $2.41_{\pm 0.03}$ & $0.41_{\pm 0.00}$ \\
     & FP64 & $0.542_{\pm 0.009}$ & $0.004_{\pm 0.000}$ & $1.54_{\pm 0.01}$ & $0.28_{\pm 0.00}$ & $2.42_{\pm 0.01}$ & $0.41_{\pm 0.00}$ \\
\midrule
A100 & FP16 & $0.572_{\pm 0.014}$ & $0.005_{\pm 0.000}$ & $0.64_{\pm 0.01}$ & $0.24_{\pm 0.01}$ & $1.57_{\pm 0.02}$ & $0.36_{\pm 0.01}$ \\
     & FP32 & $0.606_{\pm 0.007}$ & $0.006_{\pm 0.000}$ & $0.64_{\pm 0.01}$ & $0.24_{\pm 0.01}$ & $1.64_{\pm 0.04}$ & $0.36_{\pm 0.01}$ \\
     & FP64 & $0.605_{\pm 0.006}$ & $0.005_{\pm 0.000}$ & $0.64_{\pm 0.00}$ & $0.24_{\pm 0.01}$ & $1.63_{\pm 0.02}$ & $0.36_{\pm 0.01}$ \\
\midrule
H100 & FP16 & $0.422_{\pm 0.046}$ & $0.005_{\pm 0.000}$ & $0.40_{\pm 0.00}$ & $0.15_{\pm 0.00}$ & $1.03_{\pm 0.03}$ & $0.25_{\pm 0.00}$ \\
     & FP32 & $0.449_{\pm 0.048}$ & $0.004_{\pm 0.000}$ & $0.41_{\pm 0.01}$ & $0.15_{\pm 0.00}$ & $1.06_{\pm 0.04}$ & $0.25_{\pm 0.00}$ \\
     & FP64 & $0.451_{\pm 0.016}$ & $0.003_{\pm 0.000}$ & $0.41_{\pm 0.02}$ & $0.15_{\pm 0.00}$ & $1.09_{\pm 0.04}$ & $0.25_{\pm 0.00}$ \\
\midrule
H200 & FP16 & $0.475_{\pm 0.089}$ & $0.004_{\pm 0.000}$ & $0.35_{\pm 0.00}$ & $0.14_{\pm 0.00}$ & $1.01_{\pm 0.09}$ & $0.22_{\pm 0.00}$ \\
     & FP32 & $0.480_{\pm 0.005}$ & $0.005_{\pm 0.000}$ & $0.35_{\pm 0.01}$ & $0.14_{\pm 0.00}$ & $1.04_{\pm 0.09}$ & $0.22_{\pm 0.00}$ \\
     & FP64 & $0.485_{\pm 0.065}$ & $0.004_{\pm 0.001}$ & $0.35_{\pm 0.01}$ & $0.14_{\pm 0.00}$ & $1.07_{\pm 0.10}$ & $0.22_{\pm 0.00}$ \\
\bottomrule
\end{tabular}
\end{table}

In uncompiled execution (Table \ref{tab:parity_eager}), \texttt{TorchTangents} consistently outperforms the JAX-based \texttt{neural-tangents} across every architecture, GPU, and precision, while exhibiting substantially lower run-to-run variance. Under \texttt{FP32}, \texttt{TorchTangents} is $11.4\text{--}17.8\times$ faster on the MLP, $1.3\text{--}4.0\times$ faster on the CNN, and $3.7\text{--}12.7\times$ faster on the WideResNet. Thus, \texttt{TorchTangents} is particularly well suited for interactive prototyping and dynamic training loops where NTK priors are extracted on-the-fly without incurring repeated JIT recompilation costs. 

Under compiled execution (Table \ref{tab:parity_compiled}), \texttt{TorchTangents} with \texttt{torch.compile} delivers $2.8\text{--}3.2\times$ speedups on the CNN and $1.7\text{--}2.3\times$ speedups on the WideResNet, narrowing the gap to whole-program XLA compilation (\texttt{jax.jit}) to $2.5\text{--}2.7\times$ on Hopper GPUs for the CNN and $4.2\text{--}4.7\times$ for the WideResNet. Although \texttt{TorchTangents} trades some of \texttt{neural-tangents}'s compiled-mode speed, it still achieves millisecond-scale per-batch kernel evaluation on modern GPUs, providing a practical drop-in alternative for the PyTorch community.

\section{Conclusion}
\label{sec:conclusion}
\packagename{} bridges a critical gap between deep learning theory and applied practice by bringing infinite-width kernel analysis natively into the PyTorch ecosystem. Following the archival of JAX's \texttt{neural-tangents}, \packagename{} provides an actively maintained, drop-in foundation that achieves numerical parity within $\pm 0.01\%$ across 136 tests while eliminating cross-framework architectural rewrites via \texttt{tt.convert.lift}.

Our developed NTK-library delivers substantial eager-mode speedups and millisecond-scale compiled evaluation directly within PyTorch's autograd engine, making on-the-fly extraction of exact NTK priors viable inside dynamic training loops. As optimization research looks beyond flat Euclidean metrics and decoupled layer-wise spectral constraints toward explicit architecture-preconditioned methods, \packagename{} establishes the accessible, extensible systems interface needed to translate infinite-width geometric priors into practical finite-width optimizers.


\bibliography{references}


\end{document}